\PassOptionsToPackage{sort}{natbib}
\documentclass[pdflatex,sn-basic]{sn-jnl}

\usepackage{graphicx}
\usepackage{multirow}
\usepackage{amsmath,amssymb,amsfonts}
\usepackage{booktabs}
\usepackage{array}

\hypersetup{
  pdftitle={A Situational Context Model for Context-aware Prediction},
  pdfauthor={Xiaoyue Li, Fausto Giunchiglia, Haonan Zhao},
  pdfsubject={Research article},
  pdfkeywords={Personal Data Stream, Episode, Situational Context, Context-aware Prediction}
}

\begin{document}

\title[A Situational Context Model for Context-aware Prediction]{A Situational Context Model for Context-aware Prediction}

% Authors
\author[1,2]{\fnm{Xiaoyue} \sur{Li}}
\email{lixiaoyue@ccut.edu.cn}

\author[3]{\fnm{Fausto} \sur{Giunchiglia}}
\email{Fausto.giunchiglia@unitn.it}

\author*[4]{\fnm{Haonan} \sur{Zhao}}
\email{zhaohaonan@cust.edu.cn}

% Affiliations
\affil[1]{%
  \orgdiv{School of Computer Science and Engineering},
  \orgname{Changchun University of Technology},
  \orgaddress{%
    \city{Changchun},
    \postcode{130021},
    \country{China}
  }
}

\affil[2]{%
  \orgdiv{Jilin Province Key Laboratory of Complex System
  Security and Reliability},
  \orgname{Changchun University of Technology},
  \orgaddress{%
    \city{Changchun},
    \postcode{130022},
    \country{China}
  }
}

\affil[3]{%
  \orgdiv{Department of Information Engineering and Computer Science},
  \orgname{University of Trento},
  \orgaddress{%
    \city{Trento},
    \postcode{38122},
    \country{Italy}
  }
}

\affil[4]{%
  \orgdiv{School of Computer Science and Technology},
  \orgname{Changchun University of Science and Technology},
  \orgaddress{%
    \city{Changchun},
    \postcode{130022},
    \country{China}
  }
}

\abstract{Personal diaries, sensors, and questionnaires describe daily life at different temporal and semantic scales, making it difficult to connect observations that belong to the same situation. We propose a knowledge-based Situational Context Model that represents daily life as sequences of episodes. Each episode connects a person's perceived place and activity with the people and objects involved. Adjacent episodes can be grouped by place as activities change or by activity as places change. The Enhanced Entity Type Graph specifies these relationships and guides their tabular implementation. We evaluated the model using four weeks of SmartUnitn2 observations from 158 university students in Trento, enriched with OpenStreetMap data. Across 79,693 complete diary records, the number of representational units fell by 48.88\% for episodes, 76.45\% for place contexts, and 50.99\% for activity contexts. Assigning the first reported mood in each episode to all its member records recovered 90.87\% of the original mood labels. In current-state classification on matched diary records under
chronological and whole-component holdouts, the evaluated contextual
features showed no consistent Macro-F1 advantage over identical
integrated attributes and simpler temporal summaries. These findings identify a practical trade-off between compact summaries and the within-situation changes needed for downstream analysis.}


\maketitle

\section{Introduction}
\label{01-Introduction}
Research on \textit{big-thick data} combines sensor measurements
with personal accounts of everyday experience
\citep{bornakke2018big,giunchiglia2024big,kayongo2025methodology}.
The \textit{big-data} component includes GPS and accelerometer
streams, while the \textit{thick-data} component includes diaries,
annotations, and self-reports. Together, these sources describe
where people are, what they do, whom they are with, and how they
perceive their situations. Projects such as SU2OSM, StudentLife,
Reality Mining, ExtraSensory, and GLOBEM demonstrate the value of
these sources for studying daily behavior
\citep{giunchiglia2024big,wang2014studentlife,harari2020sensing,
dasilva2021daily,nepal2024collegeexperience,eagle2009inferring,
vaizman2017recognizing,vaizman2018extrasensory,xu2023globem}.
Their observations often remain distributed across sensor samples,
diary responses, surveys, and external reference data.

Organizing these observations presents two challenges. First,
sources differ in structure, sampling frequency, semantic detail,
and reliability. A sensor may record continuously, while a diary
provides occasional descriptions of the same situation. Second,
sources capture different perspectives. Sensor measurements
describe physical conditions, while self-reports convey perceived
activities, relationships, and internal states. Previous work has
examined how subjective and objective observations contribute to
behavior prediction \citep{KD-2021-Zhang-putting}. Research on mobile
assessment also emphasizes the importance of first-person accounts
for understanding subjective experience \citep{biagianti2022subjectivity}.

Context provides a basis for connecting these observations.
It is commonly defined as information that characterizes the
situation of an entity \citep{dey2001understanding}. Context-recognition
methods use sensed information to support behavior modeling and
adaptive services \citep{mader2024learning,wang2023detecting,
shen2023transfer,gowda2023analysis}. Context-aware applications also
use information about people, places, and activities to support
interaction \citep{dey2001conceptual,pournaras2021crowd,
aseniero2020activity}. For personal data streams, an additional
requirement is to identify which observations belong to the same
daily-life situation.

Context models can represent physical states
\citep{bettini2010survey,vila2023modeling} and an individual's
perception of those states \citep{giunchiglia2017personal,
giunchiglia2023context,biagianti2022subjectivity}. This provides a
common basis for organizing sensor observations and user annotations
\citep{busso2023context,giunchiglia2024big}. Earlier personal-context
models already describe activities that continue across locations
\citep{li2022representing,giunchiglia2023context}. We build on this
work by organizing the same episodes through place and activity
memberships. One view follows changing activities at a place.
The other follows an activity across places. Both retain links
to the observations supporting them.

We propose a knowledge-based \textit{Situational Context Model}
that represents daily-life situations as sequences of episodes.
Each episode relates a perceived place and activity to the people,
objects, actions, and functions involved. The Enhanced Entity Type
Graph (EETG) specifies the schema, and Entity Graphs (EGs) represent
its instances. The case study implements the organization in
tabular form and derives features for current-state classification.
We integrate SmartUnitn2 (SU2) data\footnote{Dataset information and
access details are available at
\url{https://datascientia.disi.unitn.it/projects/su2}.}
\citep{giunchiglia2022su2} with OpenStreetMap (OSM)
data\footnote{\label{fn:osm-dataset}OSM geographic extracts are
available through Geofabrik at \url{https://download.geofabrik.de/}.}
to construct SU2OSM2. The study covers 158 university students
observed over four weeks in Trento. The contributions are threefold.

\begin{itemize}
    \item We formalize two complementary ways to group the same
    temporally ordered episodes. A place-oriented context follows
    successive episodes at the same place as activities change.
    An activity-oriented context follows successive episodes of the
    same activity as places change. Both groupings retain the
    membership of the underlying episodes.

    \item We map this organization to heterogeneous personal records.
    The EETG specifies the entity types and relations, and the case
    study implements them through participant identifiers, timestamps,
    and episode and context membership fields. These fields link each
    contextual unit to its contributing diary observations.

    \item We evaluate two properties of the representation separately:
    the extent to which aggregation reduces unit counts and retains
    within-unit labels, and the predictive utility of contextual
    features relative to integrated attributes, fixed time windows,
    and simpler run summaries on matched test records.
\end{itemize}
The paper is organized as follow. Section~\ref{02-Related Work} reviews related research.
Section~\ref{03-Situational Context} defines episodes, situational
contexts, and life sequences. Section~\ref{04-Model} presents the
EETG and its mapping to personal observations.
Section~\ref{05-Case Study} describes the SU2OSM2 case study and
evaluates compactness, information retention, and classification.
Section~\ref{06-Conclusion} concludes the paper.

\section{Related Work}
\label{02-Related Work}
\subsection{Context Representation}
Context is a fundamental concept for interpreting human behaviour because the meaning of an observation depends on the situation in which it occurs. In context-aware computing, context is commonly defined as information that characterizes the situation of an entity, including a person, place, object, activity, time, and surrounding environment \citep{abowd1999towards,dey2001understanding}. This definition solved an important limitation of earlier interactive systems: user data were no longer viewed as isolated inputs, but as situated information that could support adaptive systems.
Later studies focused more explicitly on context modeling and management.  Henricksen et al. emphasized formal context models for pervasive computing, including temporal relations, quality of context, and complex relationships among context information \citep{henricksen2002modeling}. Bettini et al. reviewed major context-modeling paradigms, including key-value, markup-based, object-oriented, logic-based, and ontology-based approaches \citep{strang2004context,bettini2010survey}. Perera et al. further showed that IoT data can support intelligent services after context acquisition, modeling, reasoning, and distribution \citep{perera2014context}. These studies demonstrate that context is essential for integrating fragmented observations. Nevertheless, most of them model context as information used by systems, rather than as a scenario-level representation of human life experience.

Ontology-based approaches provide vocabularies and reasoning mechanisms
for context-aware systems. CoBrA supports the sharing of and reasoning
over descriptions of agents, places, and events
\citep{chen2003cobra}. CONON provides an extensible upper ontology for
context modeling and reasoning \citep{wang2004conon}, while SOCAM
supports the acquisition and interpretation of context for services
\citep{gu2004socam}. Our focus is the temporal membership decision
that arises when these concepts are applied to a diary: which
observations form one episode, and which successive episodes belong
to the same place-oriented or activity-oriented context?

The closest antecedents are models of personal situational context.
Li et al.\ represented life sequences as ordered contexts, described
location and event changes, and used an Entity Type Graph to represent
situations and habits \citep{li2022representing}. The Personal Context
Model subsequently used an ETG and its instances to organize personal
data streams \citep{giunchiglia2023context}. SU2OSM unified personal
observations with a reference context and supported purpose-dependent
enquiries \citep{giunchiglia2024big}. Building on these foundations,
we specify a shared episode unit and two explicit membership rules
over those units. The same episode can thus be examined as part of a
stay at a place and as part of an activity extending across places,
with both views linked to the same source observations.

\subsection{Personal Data Integration and Prediction}
\label{RW:Personal data Integration and Prediction}
The Experience Sampling Method (ESM) prompts participants to report
their activities, social context, and affect during daily life
\citep{larson1983experience,csikszentmihalyi1987validity,
shiffman2008ecological}. The Day Reconstruction Method (DRM)
reconstructs the previous day as a sequence of episodes, reducing
the need for repeated interruptions
\citep{kahneman2004survey,krueger2008reliability,diener2014review}.
Integrating these accounts with sensors and environmental data
requires rules for linking their observations in time and meaning.

Mobile sensing provides additional observations of daily behavior.
Reality Mining examined social patterns and significant locations
\citep{eagle2006reality}, while subsequent surveys documented the
use of smartphones to study activities and social behavior
\citep{lane2010mobile,harari2017smartphone}. Mobility studies also
identified regularities in individual movement
\citep{gonzalez2008mobility,song2010limits}. These findings motivate
representations that connect observations across time.

MyLifeBits and lifelogging research examined how personal digital
traces can be stored and retrieved
\citep{gemmell2002mylifebits,gurrin2014lifelogging}.
Sellen and Whittaker emphasized organizing these records to support
memory and retrieval \citep{sellen2010beyond}. For a diary, this
requires identifying the situation to which a record belongs and
retaining access to the observations associated with it.

Recent work has developed reproducible prediction pipelines and
methods for generating mobile-sensing strategies
\citep{zhang2024stressPipeline,gao2024llmSensing}.
These approaches select observations and construct features for
particular tasks. Routine-computing research examines how such
observations can describe recurring patterns of daily life
\citep{pavlov2026routine}. Our model contributes an explicit
organization of observations into episodes and contexts for
subsequent analysis.

\begin{table}[th]
\centering\small
\setlength{\tabcolsep}{4pt}
\renewcommand{\arraystretch}{1.15}
\caption{Organization and role of related approaches for modeling dimensions. }\label{tab:related}
\begin{tabular}{@{}>{\raggedright\arraybackslash}p{.30\linewidth}>{\raggedright\arraybackslash}p{.29\linewidth}>{\raggedright\arraybackslash}p{.34\linewidth}@{}}\toprule
Approach & Primary organization & Relationship to this paper \\
\midrule
Personal Context Model \citep{giunchiglia2023context} & Location, events, populations; ETG/EG & Foundation for personal-context semantics \\
SU2OSM \citep{giunchiglia2024big} & Personal/reference context unification & Foundation for source integration \\
StudentLife \citep{wang2014studentlife} & Sensor streams and self-reports & Student-behavior collection and analysis resource \\
ExtraSensory \citep{vaizman2017recognizing} & Multimodal sensing and context labels & In-the-wild context-recognition resource \\
WeNet / DiversityOne \citep{busso2025diversityone} & Sensing, diaries, surveys across countries & Broader collection setting and potential transfer resource \\
GLOBEM \citep{xu2023globem} & Longitudinal behavior across datasets & Reference for evaluating transfer across populations \\
Temporal segmentation \citep{banos2014window,dehghani2019windows} & Windows for sequential observations & Motivation for simple temporal controls; our label runs are task-specific \\
\textbf{Ours} & Episodes; place/activity contexts; life sequences & Explicit membership and temporal organization \\
\bottomrule\end{tabular}
\end{table}

Several datasets provide the empirical background for this work.
StudentLife combines smartphone sensing and self-reports to study
student behavior and well-being \citep{wang2014studentlife}.
SU2 records students' reported places, activities, social context,
and mood \citep{giunchiglia2022su2,giunchiglia2023context}.
Longer-term student sensing studies and the four-year College
Experience Study extend the observation period
\citep{roos2023smartphone,nepal2024collegeexperience}.
DiversityOne adds observations from multiple countries
\citep{busso2025diversityone}. Applying a common representation to
these collections requires accounting for differences in sampling
and label vocabularies.

Temporal segmentation provides a direct comparison for contextual
grouping. In activity recognition, window length affects the
observations available to a classifier \citep{banos2014window}.
Comparisons of overlapping and non-overlapping windows also show
that the validation design affects measured performance
\citep{dehghani2019windows}. These studies concern inertial sensing,
so their window lengths require separate assessment in a diary
setting. They motivate comparisons using the same diary records
and attributes, with an explicit temporal window or label-based run.

Table~\ref{tab:related} summarizes these approaches.
Conventional tables can store episode memberships and reproduce
the numerical summaries used in this study. The EETG specifies
the meanings of those memberships and the relationships among
the represented entities. We examine the same episode through
place- and activity-oriented contexts, retaining its links to
the contributing observations. The controlled evaluation tests
the resulting features against integrated attributes and simpler
temporal summaries.

\section{Situational Context}
\label{03-Situational Context}
\subsection{Episode}
\label{Episode Definition}
An episode represents a minimal daily-life situation from the
perspective of a focal person, denoted by \texttt{me}. Here,
\texttt{me} is a technical identifier for the person whose
observations are represented. We write the person's $i$th episode
as $E_i(\mathtt{me})$ and omit the person argument when it is clear
from the context:
\begin{equation}
E_i=\langle P_i,A_i\rangle,
\label{eq:E}
\end{equation}
where $P_i$ is the perceived place and $A_i$ is the perceived activity.
Each episode occurrence is associated with temporal information.
The index distinguishes occurrences that may share the same place
and activity at different times.

An episode can be described from a place-oriented perspective,
denoted by $E_{P,i}$, or an activity-oriented perspective, denoted
by $E_{A,i}$. These perspectives emphasize different components
of the same situation. For example, reading at home can be described
through the place, home, or through the activity, reading. In the
case-study implementation, the two views refer to the same episode
and its member observations. Their different grouping roles become
explicit at the situational-context level.

The conceptual representation distinguishes an activity from the
absence of an observation. Waiting or doing nothing can be represented
when explicitly recorded as an activity. A missing diary response
does not establish either activity. Likewise, gaps between observations
provide no evidence that the preceding situation continued.
Section~\ref{sec:episode_operationalization} specifies the recorded
labels and temporal rules used in the case study.

\noindent
\textbf{Episode populations.}
The entities and relations associated with an episode are represented
by
\begin{equation}
\operatorname{Pop}(E_i)
=
\langle
\mathcal{P}_i,\mathcal{T}_i,\mathcal{A}_i,\mathcal{F}_i
\rangle,
\label{eq:P(E)}
\end{equation}
where $\mathcal{P}_i$, $\mathcal{T}_i$, $\mathcal{A}_i$, and
$\mathcal{F}_i$ are sets of persons, things, actions, and functions,
respectively. The focal person is represented separately as
\texttt{me}; $\mathcal{P}_i$ contains other persons involved in the
episode. Persons and things are objects perceived in the situation.

Following \citet{KD-2017-ICCM}, actions describe how objects behave
or change over time, while functions describe their roles or
expected behavior. The distinction between enduring entities and
temporally extended occurrences follows \citet{P-2002-Gangemi}.
For example, when Jenni reads with Mary, Jenni is \texttt{me},
Mary belongs to $\mathcal{P}_i$, the book belongs to
$\mathcal{T}_i$, and reading is an action. A recorded roommate
relationship can describe Mary's role relative to Jenni.

\subsection{Situational Context as A Sequence of Episodes}
\label{Situational Context Definition}
A situational context organizes episodes from the perspective of
the focal person. We denote it by $C(\mathtt{me})$ and omit the
person argument when no ambiguity arises. A context is a nonempty,
temporally ordered sequence of episodes:
\begin{equation}
C=\langle E_1,\ldots,E_n\rangle,\qquad n\geq 1.
\label{eq:C}
\end{equation}
The ordering records the succession of episodes. A context with
one episode is a sequence of length one.

We distinguish place-oriented and activity-oriented contexts:
\begin{equation}
\begin{aligned}
C_P(P)
&=\langle E_1,\ldots,E_n\rangle,
& P_i&=P \quad \text{for all }i,\\
C_A(A)
&=\langle E_1,\ldots,E_m\rangle,
& A_i&=A \quad \text{for all }i.
\end{aligned}
\label{eq:context-types}
\end{equation}
A place-oriented context groups successive episodes at the same
place while activities may change. An activity-oriented context
groups successive episodes of the same activity while places may
change. Successive episodes are grouped subject to the temporal
continuity rule of the application.

For example, studying at home followed by eating at home produces
two episodes within one place context. If eating continues after
moving to a canteen, the eating episodes belong to one activity
context but to different place contexts. An episode can therefore
participate in both contextual views. The case study uses the
recorded place and activity categories without merging them into
broader activity classes.

A \textit{life sequence} selects contexts for a particular purpose.
For a selection criterion $q$, it is written as
\begin{equation}
LS_q(\mathtt{me})
=
\langle
C_{j_1}(\mathtt{me}),\ldots,C_{j_k}(\mathtt{me})
\rangle,
\label{eq:LS}
\end{equation}
where the selected contexts are ordered by their temporal information.
For example, $q$ may select contexts involving Mary or contexts
associated with studying. The selected contexts need not be
temporally adjacent, and one context may belong to several life
sequences. This organization provides a basis for retrieving
observations by purpose and examining recurring situations.
Its usefulness for retrieval and habit analysis requires
task-specific evaluation.

\section{Situational Context Model}
\label{04-Model}
This section describes the schema, instance interpretation, and
feature construction of the Situational Context Model. The EETG
defines entity types, properties, and relations. An Entity Graph
(EG) describes concrete observations according to that schema.
The case study implements this organization through integrated
tables and episode and context membership fields. The classification
models use numerical and categorical features derived from these
tables.

\subsection{Enhanced Entity Type Graph (EETG)}
\begin{figure}[tbp]
\centering
\includegraphics[width=\textwidth]{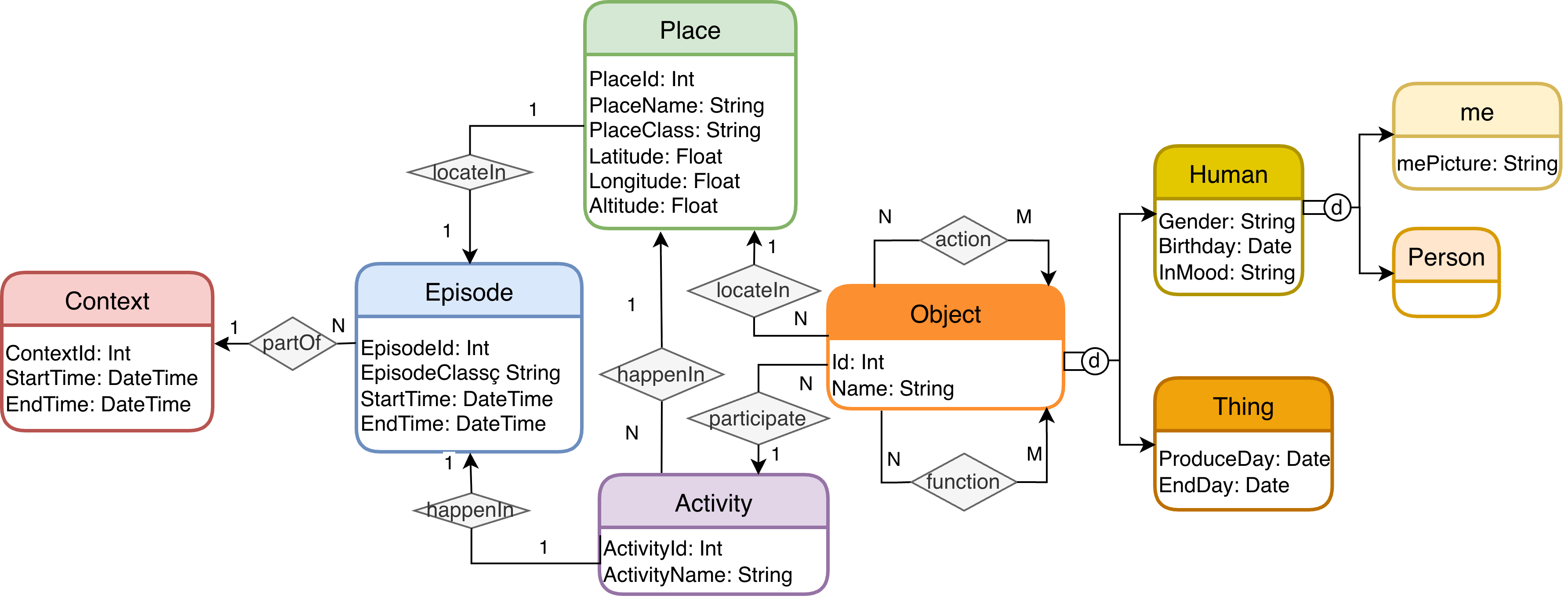}
\caption{EETG schema for the situational context of \texttt{me}.
Entity types are connected by object properties, shown as diamonds
with relationship cardinalities. Data properties describe entity
attributes. The disjoint specialization notation distinguishes
subclasses within the inheritance hierarchy.}
\label{fig:ContextETG}
\end{figure}

Following the Enhanced Entity-Relationship (EER) formalization rules, we model the \textit{Situational Context} of \texttt{me} as an EETG as shown in Figure~\ref{fig:ContextETG}.
The EETG is a schema graph whose nodes represent entity types.
Data properties describe their attributes, object properties
describe their relationships, and inheritance links express
specialization.
The EETG contains the following core entity types:
\begin{itemize}
\item \textbf{me}: it represents the individual who, from her subjective perspective, defines the situational context.

\item \textbf{Episode}: it represents the minimal scenario that is perceived by \texttt{me}.

\item \textbf{Context}: it represents a temporally ordered sequence
of one or more adjacent episodes grouped from a place-oriented
or activity-oriented perspective.

\item \textbf{Place}: it represents spaces perceived by \texttt{me}.

\item \textbf{Activity}: it represents activities that are perceived by \texttt{me}.

\item \textbf{Object}: it represents objects in the world.

\item \textbf{Human}: it represents humans.

\item \textbf{Person}: it represents humans except \texttt{me}.

\item \textbf{Thing}: it represents non-human objects.
\end{itemize}

Data properties describe the attributes of an entity type.
For example, a Place may have an identifier, name, class, and
coordinates. Each property has an associated datatype, such as
a string for a place name or a numeric value for latitude.
The case-study mapping populates these properties when the source
data provide corresponding values. Properties that are not observed
remain unpopulated.

Entity types are connected with object properties showing their relations. In the EETG, object properties are represented as rhombuses associating their cardinalities. For example, multiple \textit{Objects} \textit{locateIn} one \textit{Place}. \textit{Functions} and \textit{Actions} are modeled as \textit{Object properties} showing the relations among \textit{Objects}.  These object properties make explicit the relations among entities that are otherwise fragmented across different data sources.
The EETG also represents specialization and generalization among entity types, which are shown with the inheritance relation, represented as the circle of ``d", with double lines linking superclass entity types, and with arrows linking subclasses. A subclass inherits all data properties and object properties of its superclass, which avoids redundant schema definitions and preserves semantic consistency. For instance, \textit{Human} is a subclass of \textit{Object}. The \textit{Human} has \textit{Object}'s data properties: \textit{Id}, \textit{Name}, and \textit{Object}'s object properties: \textit{action}, \textit{function}, \textit{locateIn} and \textit{participateIn}.
Actions and functions, introduced in
Equation~\ref{eq:P(E)}, are represented through object properties
in this schema. An action describes behavior involving the
represented objects, while a function describes a role between
them. For example, a roommate relation connects Mary to the focal
person. These properties specify how observations from different
sources can be interpreted and connected.

\subsection{EETG-guided EG Generation}
An Entity Graph (EG) describes concrete entities, relations, and
attribute values according to the EETG. The case study realizes
this interpretation through integrated tables and membership
fields.

First, source observations are linked using participant and temporal
information. Diary responses supply perceived place, activity,
social context, and mood. GPS and OpenStreetMap attributes provide
spatial descriptions, while survey responses provide participant
attributes. Section~\ref{sec:SU2OSM2 Data Formalization} describes
the historical linkage procedures and their limitations.

Second, the linked fields are mapped to the schema. Place labels
and spatial attributes describe Place entities. Activity labels
describe Activity entities. Social-context responses describe
the people or relationships involved, and survey attributes
describe \texttt{me}. Unobserved properties remain unpopulated.

Third, episode and context memberships organize the linked records.
A contextual unit is identified by the combination of participant
identifier, unit type, and local unit identifier. Membership fields
associate diary records with these units. They can be projected
into typed graph relations while retaining the identities of the
source observations.

The instance interpretation associated with observation $i$ is
written as
\begin{equation}
EG_i(\mathtt{me})
=
\langle
\mathcal{V}_i,\mathcal{R}_i,\mathcal{D}_i,
\Delta t_i,\Delta s_i
\rangle,
\label{eq:EG}
\end{equation}
where $\mathcal{V}_i$ is the set of entity instances,
$\mathcal{R}_i$ is the set of typed relations, and
$\mathcal{D}_i$ contains attribute--value assignments.
$\Delta t_i$ and $\Delta s_i$ describe the associated temporal
and spatial scope.

A temporally ordered sequence of these instance interpretations
is denoted by
$\mathcal{G}(\mathtt{me})=
\langle EG_1(\mathtt{me}),\ldots,EG_n(\mathtt{me})\rangle$.
A life sequence, defined in Equation~\ref{eq:LS}, selects contexts
according to a purpose; it is not another name for this EG sequence.
The classification experiments operate on features derived from
the integrated tables. Direct graph learning and reasoning over
an exported graph are outside the evaluated implementation.

\subsection{From EGs to Context-aware Prediction}
The classification experiments use two categories of variables
derived from the tabular implementation.

\begin{itemize}
\item Integrated source attributes describe the participant and
the observed situation. Diary responses provide contextual labels,
GPS and OpenStreetMap provide spatial attributes, and survey
responses provide participant attributes.

\item Contextual variables describe the organization of observations
into episodes and contexts. The historical experiments use supplied
membership identifiers. The controlled validation instead uses
numerical summaries reconstructed within each evaluation partition.
Section~\ref{sec:partition_validation} specifies the admissible
labels and temporal information for each target.
\end{itemize}

We use place context and activity context for the conceptual units,
and \texttt{placeContext} and \texttt{activityContext} for their
stored membership fields. Membership identifiers associate
observations with units, whereas contextual summary features
describe admissible observations within those units.
Base and Full EETG denote the historical feature configurations;
Flat and MultiContext denote configurations in the controlled
validation.

\subsubsection{Operational definitions in the diary data}
\label{sec:episode_operationalization}

For participant $u$, let $r_{u,i}=(t_i,p_i,a_i)$ denote the time,
place, and activity fields of the $i$th diary observation. The time
$t_i$ is the questionnaire timestamp. Place $p_i$ is the participant's
response to \texttt{where}, such as \emph{Home} or \emph{Canteen},
and activity $a_i$ is the response to \texttt{what}, such as
\emph{Studying} or \emph{Eating}. GPS, POI, and OpenStreetMap
attributes enrich the description of a place. The diary response
supplies the place label used for segmentation.

We retain the recorded categories at their original level of detail.
For example, \emph{Other} remains a valid activity response, and
\emph{Rest/nap} retains its recorded meaning. The model can represent
\emph{waiting} or \emph{doing nothing} as an activity when a diary
vocabulary explicitly provides such a response. Neither occurs as a
distinct activity category in the analyzed SU2 data. A blank response
is treated as missing. The common complete-case validation uses records
with observed labels for all four targets. An interval without a diary
response provides no additional evidence about what the participant
was doing.

The two episode views in Section~3.1 share the same observations in
this implementation. When both place and activity are available,
consecutive records with the same pair $(p_i,a_i)$ belong to the
same episode while temporal continuity is maintained. The place view
$E_P$ describes the episode through the selected place and the activity
performed there. The activity view $E_A$ describes the same episode
through the selected activity and the place where it occurs. The
distinction becomes operational at the context level:
\texttt{placeContext} groups adjacent episodes whose place remains
unchanged, while \texttt{activityContext} groups adjacent episodes
whose activity remains unchanged.

The original comparisons use episode and context memberships supplied
before the evaluation split. A membership constructed from place or
activity can therefore carry information about that field even when
the field itself is removed from the classifier inputs. For example,
a precomputed place-context identifier can encode distinctions
between place labels. Section~\ref{sec:partition_validation} evaluates
this issue separately by rebuilding numerical features within the
training and test partitions. The target is excluded from both the
classifier inputs and the segmentation keys. Mood and social-context
classification may use observed place and activity. Place classification
uses activity alone, and activity classification uses place alone.
Global membership identifiers and completed-run sizes are excluded.
At each held-out observation, the resulting features describe only
the current and preceding admissible observations within its partition.

\noindent
\textbf{Worked example:} Table~\ref{tab:episode_construction_example} illustrates the joint place activity rule using four hypothetical observations from one participant in the same partition. The timestamps are 30 minutes apart, so all adjacent observations satisfy the 90-minute gap rule.

\begin{table}[tbp]
\centering
\small
\setlength{\tabcolsep}{4pt}
\caption{Illustrative construction of episodes and contexts when
both place and activity are available as segmentation keys.
The identifiers denote membership within this example.}
\label{tab:episode_construction_example}
\begin{tabular}{@{}llllcc@{}}
\toprule
Time & Place & Activity & Episode & Place context & Activity context \\
\midrule
09:00 & Home    & Studying & $E_1$ & $C^P_1$ & $C^A_1$ \\
09:30 & Home    & Studying & $E_1$ & $C^P_1$ & $C^A_1$ \\
10:00 & Home    & Eating   & $E_2$ & $C^P_1$ & $C^A_2$ \\
10:30 & Canteen & Eating   & $E_3$ & $C^P_2$ & $C^A_2$ \\
\bottomrule
\end{tabular}
\end{table}

At 09:00 and 09:30, both labels are unchanged, so the two observations
form episode $E_1$. Its place view describes what the participant is
doing at home; its activity view describes where the participant is
studying. Both views refer to the same two records. At 09:30, the
observed episode count is two records and the elapsed span is
30 minutes. Both values can be computed at that time. At 10:00, the change from studying to eating starts episode $E_2$.
The place remains home, so the home context $C^P_1$ includes both
$E_1$ and $E_2$. At 10:30, the move to the canteen starts episode
$E_3$ and a new place context $C^P_2$. Eating continues across the
move, so the activity context $C^A_2$ contains both $E_2$ and $E_3$.

\section{Case Study}
\label{05-Case Study}
\subsection{SU2OSM2 Data Generation}
\label{sec:SU2OSM2 Data Formalization}

This case study analyzes daily behavioral patterns of students at the University of Trento within the Trentino region. For this purpose, we construct the SU2OSM2 dataset by integrating two public data sources: the SU2 dataset and OpenStreetMap (OSM) dataset.
The EETG provides the semantic schema that determines where heterogeneous data elements should be placed. For example, OSM and POI records are integrated as properties of Place entities, survey records are integrated as properties of the me entity, and timediary answers are mapped to Place, Activity, Person, mood, and temporal properties. Episodes and situational contexts then organize these integrated entities and properties into scenario-level units, from which prediction-ready variables are derived.

The integration links diary observations to the spatial records
associated with the participants' recorded locations. Diary responses
describe perceived place, activity, social context, and mood.
GPS, POI, and OpenStreetMap attributes enrich the spatial description,
while survey responses provide participant attributes. These fields
are mapped to the corresponding EETG entity types and properties.
Some schema properties remain unpopulated because the source data
do not provide them or because they contain sensitive personal
information.

The historical integration scripts matched GPS samples from the
same participant within five minutes before or after the diary
timestamp. They applied DBSCAN to latitude, longitude, and altitude
($\epsilon=0.3$, minimum samples $=10$) and used the mean of the
largest non-noise cluster when one was available. The OSM matching
script approximated geometries using averaged vertices and applied
a nominal 50-metre nearest-neighbor threshold. The GPS dimensions
were not converted to a common physical-distance scale, and the OSM
script supplied longitude--latitude pairs to a haversine interface.
Survey identifiers were assigned from row order. The controlled
validation starts from the resulting integrated and membership tables.
Independent verification of the original joins requires the
corresponding source snapshots and participant identity mapping.

The supplied membership table retains one row per diary observation,
together with its recorded labels and unit identifiers. Several rows
can belong to the same episode or context. We therefore distinguish
the number of prompts collected, the number of records represented,
and the number of distinct participant--unit pairs.
Table~\ref{tab:compactness_audit} reports unit counts for the same
79,693 complete-case records. The 168,095 prompts describe the size
of the original collection. The previously reported counts of 40,006
episodes and 16,360 contexts refer to an earlier materialization.

In the controlled classification experiments, the gold label is the
participant's response on the held-out diary record. If two records
in the same episode contain different mood labels, each retains its
own label for training or evaluation. All four representations use
the same record identifiers within each participant, target, and
protocol. Section~\ref{sec:compression_retention} separately evaluates
the information lost when a single label is assigned to all records
in a unit.

\begin{figure}[tbp]
\centering
\includegraphics[width=0.75\textwidth]{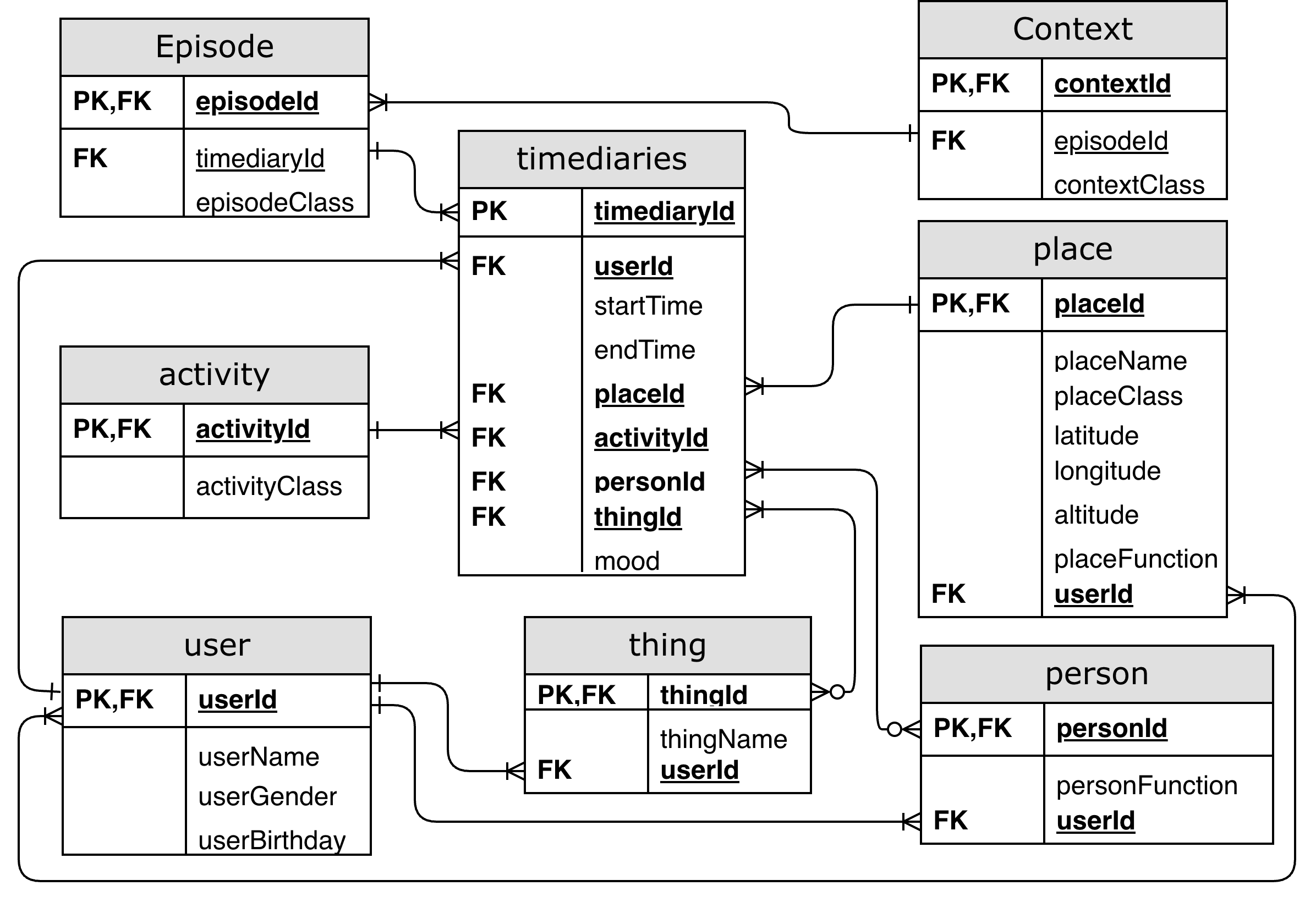}
\caption{Logical organization of SU2OSM2. Time-stamped diary
observations link the participant to places, activities, people,
and things. Episode and Context represent the grouping of these
observations. PK and FK denote primary and foreign keys, and
crow's-foot notation indicates relationship cardinality.}
\label{fig:reorganized dataset}
\end{figure}

Figure~\ref{fig:reorganized dataset} presents a logical overview of
SU2OSM2. The central \textit{timediaries} structure associates time
and mood with identifiers for the user, place, activity, person,
and thing. Episode and Context represent the temporal organization
of these observations. In the supplied membership table, each diary
row retains its recorded labels and the fields \texttt{episode},
\texttt{placeContext}, and \texttt{activityContext}. These fields
identify the units to which the observation belongs.
The \textit{personFunction} and \textit{placeFunction} fields describe
roles relative to the participant represented by \texttt{me}.
For example, \textit{personFunction} may indicate a friend, partner,
or classmate. The \textit{placeFunction} field may identify a place
as home, a canteen, or a gym.

Besides the above statistics, in the original SU2 dataset, students' daily lives are recorded as fixed-interval diary responses, where each response captures a snapshot of where the student was, what they were doing, whom they were with, and their mood. While this representation is suitable for data collection, it fragments everyday experience into many short and partially redundant observations. In contrast, our model reorganizes these observations into episodes and situational contexts, where boundaries are determined by meaningful changes in place and activity rather than by fixed sampling intervals.

The integrated dataset contains 168,095 diary prompts. The compactness
analysis uses the 79,693 complete-case records from 158 participants
for which membership in all three representations is available.
We count each distinct participant--unit pair once. For $N$ represented
records and $K$ units, the unit-count compression rate is
$\mathrm{CR}=1-K/N$, and the compactness gain is $\mathrm{CG}=N/K$.

Table~\ref{tab:compactness_audit} reports all three representations on
the same set of records. Place contexts yield the largest reduction in
unit count because several activities at the same place can belong to
one context. The membership links retain access to individual diary
observations. Section~\ref{sec:compression_retention} examines how much
of the variation within these units remains visible when a single label
is used to summarize them.

\begin{table}[tbp]
\centering
\small
\caption{Representational compactness on the same 79,693 complete-case
diary records. Units are counted separately for each participant.}
\label{tab:compactness_audit}
\begin{tabular}{@{}lrrr@{}}
\toprule
Representation & Units & Compression rate & Compactness gain \\
\midrule
\texttt{episode}         & 40,739 & 48.88\% & 1.96 \\
\texttt{placeContext}    & 18,767 & 76.45\% & 4.25 \\
\texttt{activityContext} & 39,059 & 50.99\% & 2.04 \\
\bottomrule
\end{tabular}
\end{table}

Table~\ref{tab:compactness_audit} measures the reduction in the number
of representational units over the same 79,693 diary records. The
membership links retain access to individual observations and their
recorded labels. The two contextual views preserve different
relationships among those observations. Of the 18,767 place contexts,
6,889 contain more than one observed activity label. Conversely,
1,251 of the 39,059 activity contexts span more than one place label. A single-value summary can obscure variation that is still accessible
through the underlying membership links. For example, a participant
can report a change in mood while remaining at the same place and
continuing the same activity. Section~\ref{sec:compression_retention}
quantifies this distinction by reconstructing the original labels
from episode and context summaries.

\subsection{Classification Task and Comparisons}
\label{sec:Prediction}

The prediction experiments evaluate whether the EETG-organized
representation supports the reconstruction of a target field in an
observed diary record. For participant $u$ and diary time $t$, the task
is formulated as
\begin{equation}
\hat{y}_{u,t}
=
f_u\!\left(\mathbf{x}_{u,t},\mathcal{H}^{\mathrm{obs}}_{u,<t}\right),
\end{equation}
where $\mathbf{x}_{u,t}$ contains the remaining observed attributes
associated with that record, and
$\mathcal{H}^{\mathrm{obs}}_{u,<t}$ denotes permitted historical
information. The target label and contemporaneous diary attributes
refer to the same observation time, giving a label horizon of zero.
For mood prediction, the other observed diary fields, such as place,
activity, and social context, provide contextual inputs. The
questionnaire schedule defines the observation times. Accordingly,
context-aware prediction in these experiments is formulated as
retrospective current-state classification.

The historical experiments fitted models independently for each
participant using their respective input tables. Records with
missing target values were excluded, and the target field was
removed from the classifier inputs. The evaluated estimators were
LightGBM, XGBoost, and Lag-LightGBM. Held-out target values were
masked before constructing target-lag features, and missing feature
values were handled by the tree models. This masking controls
target-label feedback through lag features but does not remove
information that may already be encoded in precomputed memberships. Classification performance is reported using accuracy, Macro-F1, and weighted F1 where available. Accuracy measures overall label
agreement, Macro-F1 gives equal weight to the evaluated classes,
and weighted F1 weights class-specific F1 scores by their test
support. These metrics are interpreted together with class
distributions and per-class precision, recall, F1, and support. Section~\ref{sec:partition_validation} provides the principal
comparisons using partition-specific feature construction and
chronological and whole-component holdouts.

The evaluation uses a retrospectively assembled integrated snapshot.
In particular, the original GPS integration includes observations
within five minutes before and after the diary time. The reported
experiments therefore assess masked-field reconstruction from this
snapshot. The repeated row-wise cross-validation used in the ablation
and participant-level analyses evaluates within-participant
classification performance; it does not estimate performance at
a positive forecasting horizon.

\subsubsection{Episode vs. SU2}
We first compare the original SU2 representation with the EETG-formalized episode representation. The original SU2 data records students' daily lives as fixed-interval time diary prompts, where each row corresponds to one questionnaire response at a predefined sampling interval. Although this format is suitable for data collection, it may fragment a continuous real-life scenario into multiple repeated observations. In contrast, the episode representation groups temporally continuous observations that share the same place and activity labels. Therefore, an episode corresponds to a minimal scenario unit in daily life rather than a single fixed-interval response.

\begin{table}[tbp]
\centering
\small
\setlength{\tabcolsep}{4pt}
\renewcommand{\arraystretch}{1.1}
\caption{ SU2 and Episode configurations for
participant-specific mood classification.}
\label{tab:episode_vs_su2_mood}
\begin{tabular}{@{}l>{\raggedright\arraybackslash}p{35mm}rr@{}}
\toprule
Representation & Model & Accuracy & Macro-F1 \\
\midrule
\multirow{3}{*}{SU2}
& LightGBM     & 0.7423 & 0.6520 \\
& XGBoost      & 0.7009 & 0.6527 \\
& Lag-LightGBM & 0.7423 & 0.6868 \\
\midrule
\multirow{3}{*}{Episode}
& LightGBM     & 0.7950 & 0.6967 \\
& XGBoost      & 0.7924 & 0.6598 \\
& Lag-LightGBM & 0.8000 & 0.6308 \\
\bottomrule
\end{tabular}
\end{table}

The original SU2 and Episode experiments scored the mood label on
each held-out row of their respective input tables. In the saved
predictions, LightGBM Macro-F1 increased from 0.6520 for SU2 to
0.6967 for Episode, whereas Lag-LightGBM Macro-F1 decreased from
0.6868 to 0.6308. The historical scoring scripts establish which
input-row labels were evaluated, but they do not establish how
conflicting source labels were resolved when the earlier Episode
input table was generated. Moreover, equal test-set sizes do not
establish that the two configurations evaluated the same observations.

We therefore interpret Table~\ref{tab:episode_vs_su2_mood} as a
comparison of the original configurations. The controlled evaluation
in Section~\ref{sec:partition_validation} addresses the narrower
question of whether episode-derived features improve classification
when the training records, test records, and record-level targets
are held fixed.

\subsubsection{Situational Context vs. SU2}

Beyond individual episodes, situational contexts organize observations into place-oriented or activity-oriented sequences. We compare SU2 with two contextual configurations, one retaining \texttt{activityContext} and the other retaining \texttt{placeContext}. The \texttt{episode} feature is excluded from both contextual configurations, and each retains only one context type. This comparison examines the predictive utility of these views for place, activity, and social annotations.

The class-distribution analysis covers both the target-specific observed populations and the common complete-case cohort used in the controlled validation. In the latter cohort of 79,693 records, \texttt{where}, \texttt{what}, and \texttt{withwhom} contain 16, 20, and 8 classes, respectively (Table~\ref{tab:classes}). The largest classes account for 44.02\%, 21.91\%, and 46.36\% of the corresponding observations, while the smallest contain 333, 38, and 1,167 records. Complete-case selection also limits the activities represented in
the evaluation. For example, the integrated diary data contain 8,600
records labeled \emph{En route}, of which only 38 remain in the common
complete-case cohort. The activity-classification results therefore
provide limited evidence about travel situations, even within this
student population.

\begin{table}[tbp]
\centering\small
\setlength{\tabcolsep}{3pt}
\caption{Class distribution in the common complete-case cohort
of 79,693 diary records used in the controlled validation.
The number of classes and the smallest and largest class counts
are reported for each target.}\label{tab:classes}
\begin{tabular}{@{}lrrrr@{}}\toprule
Target & Classes & Smallest class & Largest class & Largest share \\
\midrule
mood & 5 & 1,355 & 47,254 & 59.30\% \\
where & 16 & 333 & 35,078 & 44.02\% \\
what & 20 & 38 & 17,459 & 21.91\% \\
withwhom & 8 & 1,167 & 36,949 & 46.36\% \\
\bottomrule\end{tabular}
\end{table}

Table~\ref{tab:context_ablation} reports the original configurations
for which test predictions could be verified. Each available
configuration contains 790 test predictions. For a given target,
the two context representations share all 790 test records. By
contrast, the SU2 test set shares only 10 records with either context
representation for activity and nine for social context. Differences
from SU2 consequently reflect differences in both representation and
test-set composition.

Among the historical contextual configurations evaluated on the
shared activity test records, XGBoost with
\texttt{placeContext} achieved accuracy, Macro-F1, and weighted F1
of 0.7253, 0.5967, and 0.7130, respectively.

\begin{table}[tbp]
\centering
\small
\setlength{\tabcolsep}{3pt}
\renewcommand{\arraystretch}{1.1}
\caption{Historical SU2 and situational-context classification
configurations using precomputed memberships.}
\label{tab:context_ablation}

\begin{tabular}{@{}ll>{\raggedright\arraybackslash}p{29mm}rrr@{}}
\toprule
Target & Retained Context & Model & Accuracy & Macro-F1 & Weighted F1 \\
\midrule

\multirow{9}{*}{\texttt{where}}
& \multirow{3}{*}{\texttt{SU2}}
& LightGBM & 0.8582 & 0.6743 & 0.8301\\
& & XGBoost & 0.8542 & 0.7084 & 0.7928\\
& & Lag-LightGBM& 0.8519 & 0.6911  & 0.8017\\
\cmidrule{2-6}

& \multirow{3}{*}{\texttt{activityContext}}
& LightGBM & 0.8747 & \textbf{0.8098} & \textbf{0.8341}\\
& & XGBoost & 0.8544 & 0.7246 & 0.7466\\
& & Lag-LightGBM & \textbf{0.8806} & 0.7695 & 0.8248\\
\cmidrule{2-6}

& \multirow{3}{*}{\texttt{placeContext}}
& LightGBM & 0.8772 & 0.8015 & 0.8203\\
& & XGBoost & 0.8544 & 0.7256 & 0.7453\\
& & Lag-LightGBM & 0.8734 & 0.7571 & 0.7630\\

\midrule

\multirow{9}{*}{\texttt{what}}
& \multirow{3}{*}{\texttt{SU2}}
& LightGBM & 0.5835 & 0.4519 & 0.5752\\
& & XGBoost & 0.6089 & 0.4929 & 0.5916\\
& & Lag-LightGBM & 0.5899 & 0.4481 & 0.5801 \\
\cmidrule{2-6}

& \multirow{3}{*}{\texttt{activityContext}}
& LightGBM & 0.7165 & 0.5845 & 0.7063\\
& & XGBoost & 0.7203 & 0.5875 & 0.7008\\
& & Lag-LightGBM & 0.7063 & 0.5335 & 0.6993\\
\cmidrule{2-6}

& \multirow{3}{*}{\texttt{placeContext}}
& LightGBM & 0.7101 & 0.5712 & 0.7012\\
& & XGBoost & \textbf{0.7253} & \textbf{0.5967}  & \textbf{0.7130} \\
& & Lag-LightGBM & 0.7101 & 0.5367 & 0.6991\\

\midrule

\multirow{9}{*}{\texttt{withwhom}}
& \multirow{3}{*}{\texttt{SU2}}
& LightGBM & 0.7418 & 0.7277 & 0.7388 \\
& & XGBoost & 0.7367 & 0.7415 & 0.7303\\
& & Lag-LightGBM & 0.7734 & 0.7569 & 0.7695\\
\cmidrule{2-6}

& \multirow{3}{*}{\texttt{activityContext}}
& LightGBM & 0.7987 & 0.7833 & 0.7962\\
& & XGBoost & 0.7823 & 0.7807 & 0.7787 \\
& & Lag-LightGBM & 0.8101 & 0.7869 & 0.8084\\
\cmidrule{2-6}

& \multirow{3}{*}{\texttt{placeContext}}
& LightGBM & 0.7937 & 0.7768 & 0.7921\\
& & XGBoost & 0.7835 & 0.7833 & 0.7796\\
& & Lag-LightGBM & \textbf{0.8127} & \textbf{0.7885} & \textbf{0.8111}\\

\bottomrule
\end{tabular}
\end{table}

Participant-level comparisons in the chronological and whole-component validation experiments use a fixed participant-specific class vocabulary across methods. A sensitivity analysis also computes Macro-F1 over classes with at least five test observations and includes participants with at least two qualifying classes. For \texttt{where}, \texttt{what}, and \texttt{withwhom}, this criterion retains 152, 158, and 156 participants under chronological holdout, and 154, 158, and 157 under whole-component holdout, out of 158 participants in each case. Eligibility depends on the true test-label counts and is held fixed across compared methods. The full-vocabulary and thresholded scores are both included in the supplementary participant-level results, allowing performance over all observed classes to be considered alongside performance over classes with greater test support.

The relative ranking of the two contextual views depends on the
target and metric. Section~\ref{sec:partition_validation} examines
their feature projections using matched input attributes, record-level
labels, and test observations.

\subsection{Feature Ablation Study}
\label{subsec:ablation-rf-context}

This historical ablation examines how mood-classification scores
varied across the original feature configurations. Mood is a
subjective state rather than a field used directly to define
episode or context boundaries. Nevertheless, the contextual
membership variables were precomputed before evaluation.
The analysis therefore describes associations between the tested
feature configurations and their scores under the original
protocol. The incremental contribution of partition-specific
contextual features is evaluated separately in
Section~\ref{sec:partition_validation}.

We compare nine feature groups, denoted G0 to G8 (Group0 to Group8). G0 is the original SU2, G1 uses the integrated attributes in the Episode dataset, but removes \texttt{episode}, \texttt{placeContext}, and \texttt{activityContext}. G2 to G8 add these generated units individually and in combination. All experiments use Random Forest with the same preprocessing and the same repeated cross-validation protocol: five-fold cross-validation repeated five times. We report the mean and standard deviation of Accuracy and Macro-F1 score. The paired Wilcoxon signed-rank test is computed against G0 at the fold level.

\begin{table}[tbp]
\centering
\footnotesize
\setlength{\tabcolsep}{3pt}
\renewcommand{\arraystretch}{1.1}
\caption{Historical Random Forest ablation for mood classification
under five repetitions of five-fold row-wise cross-validation.
G0 uses SU2, G1 uses integrated attributes, and G2 to G8 add
precomputed episode and context membership variables.}
\label{tab:rf-mood-ablation}
\begin{tabular}{@{}l>{\raggedright\arraybackslash}p{0.28\linewidth}rrr@{}}
\toprule
Group & Feature setting & Accuracy & Macro-F1 & $\Delta$Macro-F1 \\
\midrule
G0 & SU2 & $0.7037 \pm 0.0191$ & $0.4511 \pm 0.0264$ & -- \\
G1 & base & $0.7120 \pm 0.0238$ & $0.4572 \pm 0.0254$ & $+0.0061$ \\
G2 & base + episode & $0.7295 \pm 0.0208$ & $0.4699 \pm 0.0245$ & $+0.0188$ \\
G3 & base + \mbox{placeContext} & $0.7327 \pm 0.0211$ & $0.4738 \pm 0.0256$ & $+0.0227$ \\
G4 & base + \mbox{activityContext} & $0.7285 \pm 0.0243$ & $0.4704 \pm 0.0211$ & $+0.0193$ \\
G5 & base + episode + \mbox{placeContext} & $0.7413 \pm 0.0198$ & $0.4804 \pm 0.0234$ & $+0.0293$ \\
G6 & base + episode + \mbox{activityContext} & $0.7401 \pm 0.0250$ & $0.4780 \pm 0.0308$ & $+0.0269$ \\
G7 & base + \mbox{placeContext} + \mbox{activityContext} & $0.7379 \pm 0.0236$ & $0.4775 \pm 0.0306$ & $+0.0264$ \\
G8 & base + all three & $\mathbf{0.7490 \pm 0.0245}$ & $\mathbf{0.4856 \pm 0.0316}$ & $\mathbf{+0.0345}$ \\
\bottomrule
\end{tabular}
\end{table}

Table~\ref{tab:rf-mood-ablation} reports the original Random Forest
ablation under five repetitions of five-fold row-wise cross-validation.
Mean mood Macro-F1 was 0.4511 for G0, 0.4572 for G1, and 0.4856
for G8. G1 uses the integrated attributes, and G8 adds all three
precomputed membership variables. These means describe the
performance of the tested configurations under row-wise splitting.

The repeated folds share participants and overlapping training
records, so fold-level signed-rank tests are treated as exploratory.
The participant-level analysis in
Section~\ref{sec:historical_participant} summarizes variation across
people under these historical conditions. It does not remove the
limitations associated with precomputed memberships.
Conclusions about incremental predictive performance are based on
the controlled validation in
Section~\ref{sec:partition_validation}.

\subsection{Exploratory Participant Analysis Results}
\label{sec:historical_participant}

This historical participant-level analysis uses precomputed
episode and context memberships. The common complete-case
population contains 79,693 timestamped records from 158
participants, with 270--667 records per participant. Base
corresponds to G1 and Full EETG to G8.

For each participant and target, the configurations were evaluated
on identical splits using five repetitions of five-fold
cross-validation. Within each repetition, out-of-fold predictions
were pooled and Macro-F1 was calculated over a fixed
participant-specific label vocabulary. Repetition-level scores
were then averaged to obtain one score per participant and method.
When class counts did not permit stratification, repeated shuffled
$K$-fold splitting was used. Preprocessing was fitted on training
folds only. Lag-LightGBM used the immediately preceding target
label only when it belonged to the training fold; held-out labels
were masked before lag construction, and missing lags were not
imputed. 

Each comparison produced one paired score difference per
participant. We applied two-sided Wilcoxon signed-rank tests
across participants and Holm correction across the prespecified
family of 48 representation--target--model comparisons.
We report the median paired difference, a 95\% BCa confidence
interval from 10,000 participant-bootstrap resamples, and the
proportion with a positive difference. These estimates describe
the historical evaluation conditions. The controlled analysis
in Section~\ref{sec:partition_validation} evaluates features
reconstructed after partitioning.

\begin{table}[tbp]
\centering
\footnotesize
\setlength{\tabcolsep}{3pt}
\renewcommand{\arraystretch}{1.1}
\caption{Historical participant-level Macro-F1 comparison of
Base (G1) and Full EETG (G8) under repeated row-wise
cross-validation with precomputed memberships.
Intervals are 95\% participant-bootstrap BCa intervals.}
\label{tab:user_full_vs_base}
\begin{tabular}{@{}llrrrcr@{}}
\toprule
Target & Model & \shortstack{Base\\median} & \shortstack{Full\\median}
& \shortstack{Median Macro-F1 $\Delta$\\{[95\% CI]}} & \shortstack{Improved\\users} & $p_{\mathrm{Holm}}$ \\
\midrule
Mood & LightGBM
& 0.461 & 0.469 & 0.000 [0.000, 0.002] & 54.4\% & $<0.001$ \\

Mood & XGBoost
& 0.424 & \textbf{0.491} & \textbf{0.025 [0.019, 0.030]} & 88.6\% & $<0.001$ \\

Mood & Lag-LightGBM
& 0.464 & 0.472 & 0.000 [0.000, 0.001] & 53.2\% & $<0.001$ \\

Where & LightGBM
& 0.572 & 0.575 & 0.000 [0.000, 0.000] & 44.3\% & 0.127 \\

Where & XGBoost
& 0.576 & \textbf{0.594} & \textbf{0.027 [0.022, 0.031]} & 94.3\% & $<0.001$ \\

Where & Lag-LightGBM
& 0.580 & 0.580 & 0.000 [0.000, 0.000] & 37.3\% & 1.000 \\

What & LightGBM
& 0.418 & 0.423 & 0.000 [0.000, 0.001] & 57.0\% & $<0.001$ \\

What & XGBoost
& 0.417 & \textbf{0.427} & \textbf{0.016 [0.013, 0.018]} & 95.6\% & $<0.001$ \\

What & Lag-LightGBM
& 0.411 & 0.415 & 0.000 [0.000, 0.000] & 48.1\% & 0.005 \\

With whom & LightGBM
& 0.683 & 0.685 & 0.000 [0.000, 0.001] & 54.4\% & $<0.001$ \\

With whom & XGBoost
& 0.676 & \textbf{0.696} & \textbf{0.016 [0.013, 0.019]} & 90.5\% & $<0.001$ \\

With whom & Lag-LightGBM
& 0.682 & 0.686 & 0.000 [0.000, 0.000] & 43.7\% & 0.139 \\
\bottomrule
\end{tabular}
\end{table}

Under the historical row-wise protocol, nine of the twelve
Macro-F1 comparisons met the Holm-adjusted 0.05 threshold.
Four comparisons had BCa confidence intervals entirely above
zero; these were the XGBoost comparisons, with median paired
differences ranging from 0.016 to 0.027
(Table~\ref{tab:user_full_vs_base}). Several other statistically
significant comparisons had median differences that rounded
to zero at the reported precision. Statistical significance
therefore does not by itself indicate a substantial or consistent
performance improvement. These estimates remain specific to
the historical protocol and precomputed memberships.

\begin{table}[tbp]
\centering
\footnotesize
\setlength{\tabcolsep}{3pt}
\renewcommand{\arraystretch}{1.1}
\caption{Historical participant-level accuracy comparison of
Base (G1) and Full EETG (G8) under repeated row-wise
cross-validation with precomputed memberships.
Intervals are 95\% participant-bootstrap BCa intervals.}
\label{tab:user_accuracy_full_vs_base}
\begin{tabular}{@{}llrrrcr@{}}
\toprule
Target & Model & \shortstack{Base\\median} & \shortstack{Full\\median} & \shortstack{Median Accuracy $\Delta$\\{[95\% CI]}} & \shortstack{Improved\\users} & $p_{\mathrm{Holm}}$ \\
\midrule
Mood & LightGBM & 0.770 & 0.782 & 0.0002 [0.0000, 0.0012] & 50.6\% & $<0.001$ \\
Mood & XGBoost & 0.778 & \textbf{0.812} & \textbf{0.0166 [0.0130, 0.0218]} & 93.0\% & $<0.001$ \\
Mood & Lag-LightGBM & 0.800 & 0.799 & 0.0000 [0.0000, 0.0004] & 47.5\% & $<0.001$ \\
Where & LightGBM & 0.860 & 0.862 & 0.0000 [0.0000, 0.0007] & 50.0\% & $<0.001$ \\
Where & XGBoost & 0.878 & \textbf{0.900} & \textbf{0.0185 [0.0157, 0.0228]} & 96.8\% & $<0.001$ \\
Where & Lag-LightGBM & 0.875 & 0.877 & 0.0000 [0.0000, 0.0003] & 43.7\% & 0.001 \\
What & LightGBM & 0.642 & 0.648 & 0.0004 [0.0000, 0.0011] & 51.3\% & $<0.001$ \\
What & XGBoost & 0.669 & \textbf{0.684} & \textbf{0.0160 [0.0133, 0.0183]} & 95.6\% & $<0.001$ \\
What & Lag-LightGBM & 0.653 & 0.655 & 0.0000 [0.0000, 0.0007] & 48.1\% & 0.001 \\
With whom & LightGBM & 0.827 & 0.831 & 0.0003 [0.0000, 0.0008] & 51.3\% & $<0.001$ \\
With whom & XGBoost & 0.843 & \textbf{0.855} & \textbf{0.0130 [0.0095, 0.0150]} & 88.6\% & $<0.001$ \\
With whom & Lag-LightGBM & 0.846 & 0.846 & 0.0000 [0.0000, 0.0004] & 45.6\% & $<0.001$ \\
\bottomrule
\end{tabular}
\end{table}

All twelve historical accuracy comparisons met the
Holm-adjusted 0.05 threshold, but only four had confidence
intervals for the median paired difference entirely above zero
(Table~\ref{tab:user_accuracy_full_vs_base}).
For the remaining comparisons, the small median changes and
intervals extending to zero provide limited evidence of a
practically substantial improvement. These historical results
are considered separately from the controlled comparisons
in Section~\ref{sec:partition_validation}.

The original complete-context holdout kept whole supplied units
together during splitting. The grouping unit was a place context
for place classification, an activity context for activity
classification, and an episode for mood and social-context
classification. Under this protocol, the median XGBoost accuracy
difference between Full EETG and Base was $+0.0150$ for mood, $+0.0088$
for social context, and $-0.0089$ for activity. Thus, gains observed
under row-wise splitting did not carry over uniformly when complete
units were held out. This historical comparison still used precomputed
memberships. Section~\ref{sec:partition_validation} evaluates a
different grouped protocol, in which the splitting groups use only
admissible non-target labels and numerical features are reconstructed
after partitioning.

To examine how performance differences varied across participants,
we ranked all 158 participants by their mean out-of-fold Base accuracy
across the five cross-validation repetitions. For each target and
model, we divided the ranking into quartiles, resolving ties by
participant identifier. Q1 contains the participants with the lowest
baseline accuracy and Q4 those with the highest. The four groups
contain 40, 39, 39, and 40 participants, respectively.

\begin{table}[tbp]
\centering
\small
\setlength{\tabcolsep}{4pt}
\caption{Historical exploratory analysis of median paired
accuracy changes, in percentage points, by baseline-accuracy
quartile under repeated row-wise cross-validation.}
\label{tab:user_baseline_quartiles}
\begin{tabular}{@{}llrrrr@{}}
\toprule
Target & Model & Q1 & Q2 & Q3 & Q4 \\
       &       & ($n=40$) & ($n=39$) & ($n=39$) & ($n=40$) \\
\midrule
\texttt{mood}
& LightGBM     & 0.000 & 0.135 & 0.000 & 0.000 \\
& XGBoost      & 3.039 & 3.053 & 1.491 & 0.279 \\
& Lag-LightGBM & 0.019 & 0.036 & 0.041 & 0.000 \\
\midrule
\texttt{where}
& LightGBM     & 0.000 & 0.066 & 0.039 & 0.000 \\
& XGBoost      & 3.484 & 2.878 & 1.663 & 0.521 \\
& Lag-LightGBM & 0.000 & 0.000 & 0.038 & 0.016 \\
\midrule
\texttt{what}
& LightGBM     & 0.019 & 0.049 & 0.051 & 0.000 \\
& XGBoost      & 1.777 & 1.892 & 1.351 & 1.469 \\
& Lag-LightGBM & 0.000 & 0.000 & 0.075 & 0.000 \\
\midrule
\texttt{withwhom}
& LightGBM     & 0.053 & 0.079 & 0.000 & 0.016 \\
& XGBoost      & 2.397 & 1.969 & 0.746 & 0.502 \\
& Lag-LightGBM & 0.000 & 0.000 & 0.000 & 0.000 \\
\bottomrule
\end{tabular}
\end{table}

Table~\ref{tab:user_baseline_quartiles} shows that the size of the
accuracy change depended on both the target and the model. For XGBoost,
the median gain for place classification declined from 3.484 percentage
points in Q1 to 0.521 in Q4. Social-context classification showed a
similar pattern, with gains of 2.397 and 0.502 points, respectively.
For activity classification, the difference between Q1 and Q4 was
smaller (1.777 versus 1.469 points). The two LightGBM models generally
showed smaller changes across quartiles.

These exploratory comparisons describe variation within the evaluated
participants. Lower baseline accuracy leaves more room for improvement,
and the baseline score itself enters the paired difference. Both
properties affect the interpretation of associations between baseline
accuracy and observed gain.

\subsection{Controlled Validation of Contextual Features}
\label{sec:partition_validation}

This section provides the principal evidence concerning the
incremental predictive utility of the evaluated contextual
features. Unlike the historical comparisons, it holds the source
attributes and diary-level prediction instances fixed and
reconstructs contextual features within the training and test
partitions. We compared four feature representations on the same training and
test records within each participant, target, and validation protocol.
All four used the same integrated source attributes and time features.
Flat is the conventional feature-engineering baseline and uses these
attributes without episode or context variables. Window90 adds
summaries over a trailing 90-minute window, including the number of
observations, elapsed time, number of distinct admissible labels, and
number of label transitions. JointRun adds the observed record count
and elapsed time in the current run of unchanged admissible labels.
MultiContext extends JointRun with separate place and activity run
summaries and the number of joint episodes within each run, where
the corresponding labels are admissible. Model hyperparameters are
held fixed across representations for each estimator. Differences
between representations therefore reflect the added features under
matched source attributes, diary-level labels, and prediction instances.

Episode, context, and window features are constructed independently
within each partition. Records are processed in temporal order,
and each feature summarizes only observations up to the current
record. A new run starts when an admissible label changes, the gap
exceeds 90 minutes, temporal order is interrupted, or an eligible
position is omitted within a partition. The features include current
run counts and elapsed times. Global episode/context identifiers and
completed-run sizes are excluded from classifier inputs. Categorical
encoding and constant-feature filtering are fitted on training
data only.

The target field is excluded from both the input attributes and the
segmentation keys. Mood and social-context classification may use
both observed place and activity labels. Place classification uses
activity-based segmentation, while activity classification uses
place-based segmentation.

Chronological holdout reserves the last 20\% of each participant's
ordered eligible records for testing. Training candidates are drawn
from the first 80\%, with records within 90 minutes of the first test
timestamp excluded. This purge separates the last training observation
from the first test observation by more than the maximum feature
window.

Whole-component holdout groups consecutive observations that share
at least one admissible segmentation label, subject to the time-gap
and timestamp-order rules. Connected components are formed separately
for each participant and target. A single group split assigns 20\%
of the components to testing using seed $42+u$, where $u$ is the
integer participant identifier. The proportion of test records can
therefore vary with component size. Components determine split
membership only, and no component is shared between training and
testing. Features are then reconstructed independently within each
partition. This protocol evaluates held-out groups for known
participants and allows training groups that occur later in time
than a given test group.

Lag-LightGBM uses the immediately preceding target value only when
that value belongs to the training partition and the elapsed time is
positive and at most 90 minutes. Held-out target labels are masked
throughout and are never fed back into subsequent predictions.
Under chronological holdout, the purge leaves no eligible test-time
target lag. These rules establish the information available for
retrospective classification at the diary timestamp. The integrated
GPS snapshot includes measurements up to five minutes after that
timestamp, so an online forecasting evaluation would require a
different upstream matching rule. All three boosting configurations used 50 trees, a learning rate
of 0.08, and random seed 42. The two LightGBM configurations used 15 leaves and a minimum of 10 observations per leaf. XGBoost used
histogram-based training, maximum depth 3, minimum child weight 1,
and row and column subsampling fractions of 1. Categorical encoders
and constant-feature filters were fitted on the training rows only.
The mood Random Forest
sensitivity analysis used 100 trees, maximum depth 8, a minimum leaf
size of 3, and balanced-subsample class weights.

\begin{table}[htbp]
\centering\small
\setlength{\tabcolsep}{3pt}
\caption{Controlled chronological validation with LightGBM.}\label{tab:chrono}
\begin{tabular}{@{}llrrr@{}}\toprule
Target & Representation & Accuracy & Macro-F1 & Weighted F1 \\
\midrule
mood & Flat & 0.6914 & 0.5023 & 0.6877 \\
mood & Window90 & 0.6937 & 0.5059 & 0.6903 \\
mood & JointRun & 0.6939 & 0.5122 & 0.6889 \\
mood & MultiContext & 0.6936 & 0.4945 & 0.6857 \\
where & Flat & 0.6585 & 0.4593 & 0.6529 \\
where & Window90 & 0.6549 & 0.4528 & 0.6498 \\
where & JointRun & 0.6600 & 0.4585 & 0.6535 \\
where & MultiContext & 0.6600 & 0.4585 & 0.6535 \\
what & Flat & 0.4625 & 0.3238 & 0.4735 \\
what & Window90 & 0.4671 & 0.3186 & 0.4744 \\
what & JointRun & 0.4592 & 0.3220 & 0.4678 \\
what & MultiContext & 0.4592 & 0.3220 & 0.4678 \\
withwhom & Flat & 0.6599 & 0.5675 & 0.6545 \\
withwhom & Window90 & 0.6589 & 0.5684 & 0.6539 \\
withwhom & JointRun & 0.6601 & 0.5654 & 0.6551 \\
withwhom & MultiContext & 0.6604 & 0.5691 & 0.6554 \\
\bottomrule\end{tabular}
\end{table}

\begin{table}[hbtp]
\centering\small
\setlength{\tabcolsep}{3pt}
\caption{Controlled whole-component validation with LightGBM.}\label{tab:group}
\begin{tabular}{@{}llrrr@{}}\toprule
Target & Representation & Accuracy & Macro-F1 & Weighted F1 \\
\midrule
mood & Flat & 0.7472 & 0.5514 & 0.7377 \\
mood & Window90 & 0.7505 & 0.5612 & 0.7417 \\
mood & JointRun & 0.7480 & 0.5511 & 0.7387 \\
mood & MultiContext & 0.7443 & 0.5475 & 0.7352 \\
where & Flat & 0.8191 & 0.6496 & 0.8102 \\
where & Window90 & 0.8177 & 0.6534 & 0.8094 \\
where & JointRun & 0.8198 & 0.6514 & 0.8112 \\
where & MultiContext & 0.8198 & 0.6514 & 0.8112 \\
what & Flat & 0.5441 & 0.4013 & 0.5361 \\
what & Window90 & 0.5451 & 0.3990 & 0.5361 \\
what & JointRun & 0.5466 & 0.4050 & 0.5382 \\
what & MultiContext & 0.5466 & 0.4050 & 0.5382 \\
withwhom & Flat & 0.7582 & 0.7068 & 0.7564 \\
withwhom & Window90 & 0.7554 & 0.7079 & 0.7531 \\
withwhom & JointRun & 0.7570 & 0.7111 & 0.7552 \\
withwhom & MultiContext & 0.7560 & 0.7086 & 0.7538 \\
\bottomrule\end{tabular}
\end{table}

Tables~\ref{tab:chrono} and~\ref{tab:group} report scores pooled over
the matched test records. Under chronological holdout with LightGBM,
mood Macro-F1 was 0.5023 for Flat, 0.5059 for Window90, 0.5122 for
JointRun, and 0.4945 for MultiContext. Under whole-component holdout,
the corresponding scores were 0.5514, 0.5612, 0.5511, and 0.5475.
For activity classification, JointRun and MultiContext use place as
their single admissible segmentation key and yield the same scores
in both tables.

For each contrast, we calculated one paired score difference per
participant. We report the median difference, a 95\% percentile
interval from 10,000 participant bootstrap resamples, and a two-sided
Wilcoxon signed-rank test. Within each boosting model, protocol,
and metric, Holm correction covered four targets and three
MultiContext contrasts: Flat, Window90, and JointRun. None of the 72
primary Macro-F1 contrasts had both a positive lower confidence
limit for the median difference and Holm-adjusted $p<0.05$. This
result does not establish equivalence. To describe the magnitude
of individual changes, we also report the fraction of participants
gaining at least 0.01 in Macro-F1. For chronological mood
classification with LightGBM, the median MultiContext-minus-Flat
difference was zero, although 20.3\% of participants gained at
least one percentage point.

For each target and holdout protocol, we also ranked all participants
by target-label entropy calculated from training observations only.
Ties were resolved by participant identifier, yielding four groups
of 40, 39, 39, and 40 participants. Group membership was shared
across models within each target and protocol. The supplementary
results give the median paired Macro-F1 change and the proportion
improving in each group. Both holdout protocols evaluate participants whose records also
contributed to model training. Chronological holdout tests
classification on later observations from the same participant
within the four-week study period. Whole-component holdout tests
classification on groups of observations withheld together from
that participant's training data. The results therefore characterize
within-participant generalization. Performance for a previously
unseen participant is a separate question, and the use of one
chronological cutoff and one grouped split per participant leaves
variation across alternative splits unresolved.

\subsection{Compactness, information retention, and participant variability}
\label{sec:compression_retention}

We examined what happens when a representational unit is summarized
by one target label. For each episode or context, we assigned its
first observed target label to all member records and calculated the
proportion of original labels recovered. We also calculated the
recovery attainable by assigning the most frequent label within each
unit. This retrospective majority-label summary gives the maximum
recovery achievable with one label per unit.

Among the 40,739 episodes, 3,890 (9.55\%) contain multiple mood
labels and 1,746 (4.29\%) contain multiple social-context labels.
Using the first observed label reconstructs 90.87\% of mood and
95.95\% of social-context observations at the episode level. At the
place-context level, first-label recovery for the same two targets
falls to 79.66\% and 81.09\%, respectively. For mood, even a
retrospective majority-label summary recovers only 93.27\% of the
observations within episodes. For activity, the first label of a
place context recovers 56.57\% of its member records' activity
labels. These values quantify the information retained by a
single-label summary. The ordered member records remain available
when the analysis requires the original within-unit changes.

\begin{figure}[tbp]
\centering
\includegraphics[width=\linewidth]{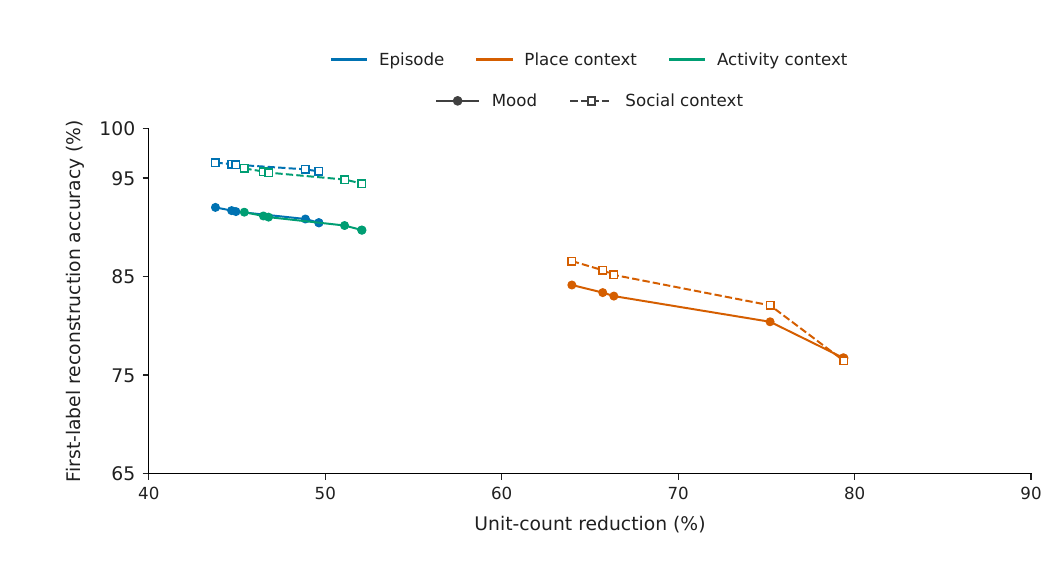}
\caption{Unit-count reduction and first-label recovery on the same
79,693 records. Colors distinguish episode, place-context, and
activity-context summaries. Solid lines with filled circles show
mood, and dashed lines with open squares show social context.
Points correspond to maximum gaps of 30, 60, 90, 180, and 1,440
minutes and no limit, connected in that order.}
\label{fig:compression_loss}
\end{figure}

To examine the effect of granularity, we resegmented the same records
using maximum gaps of 30, 60, 90, 180, and 1,440 minutes, and no
maximum gap. Adjacent observations were merged while the defining
labels remained unchanged. Increasing the allowable gap from
30 minutes to no limit raised episode unit-count reduction from
43.78\% to 49.64\%, while first-label mood recovery fell from 92.01\%
to 90.44\% (Figure~\ref{fig:compression_loss}). These alternative
segmentations quantify how the gap rule changes both compactness
and reconstruction on a fixed set of observations.

For participant $u$, we calculated episode compression as $1-K_u/N_u$,
where $N_u$ is the number of covered records and $K_u$ the number of
episodes. We measured activity-label diversity by Shannon entropy
over that participant's covered records. Across all 158 participants,
higher activity entropy was associated with lower episode compression
(Spearman $\rho=-0.6345$, Holm-adjusted $p<0.001$ across the four
target-entropy comparisons). From the lowest to the highest
activity-entropy quartile, median episode compression was 55.40\%,
49.32\%, 46.05\%, and 43.33\%. The corresponding associations for
mood, place, and social-label entropy did not reach the adjusted
0.05 threshold. Entropy here describes diversity in the distribution
of labels; transition frequency would require a separate analysis of
their temporal order.

We also examined whether participants with greater episode
compression showed larger Macro-F1 gains from MultiContext
relative to Flat. None of the 26 ''target-model-protocol"
correlations reached the Holm-adjusted 0.05 threshold
(smallest adjusted $p=0.5503$). Repeated place and activity labels
can reduce the number of units needed to organize a diary,
while changes in mood or social context may still occur within
those units. Retaining the ordered member records keeps these
changes accessible. The representation may be useful when an analysis requires explicit connections between a contextual summary and its supporting observations. Episode memberships allow an analyst to trace a summary to the diary records contributing to it and
inspect changes hidden by a single-label summary. Place contexts
can support the retrieval of successive activities recorded at
the same place. Activity contexts can support the examination
of an activity continuing across different locations, while
retaining the temporal order and source observations.

\section{Conclusion}
\label{06-Conclusion}
This paper introduced a knowledge-based Situational Context Model for organizing heterogeneous personal observations at the level of daily-life situations. An episode links a person's perceived place and activity with the people and objects involved. A situational context then organizes successive episodes from either a place-oriented or an activity-oriented perspective. This distinction allows the model to represent both a sequence of different activities at home and an activity that continues across places. At the schema level, the Enhanced Entity Type Graph (EETG) specifies the relevant entities, properties, and relations. In the case study, a tabular implementation records episode and context memberships and connects each unit to the diary observations from which its features are derived.

The case study used four weeks of observations from 158 university students in Trento. The 79,693 complete-case records comprised 40,739 episodes, 18,767 place contexts, and 39,059 activity contexts. Place contexts yielded the largest reduction in unit count because several activities could occur successively at the same place. The degree of compression also varied across participants. Median episode compression decreased from 55.40\% in the lowest activity-label entropy quartile to 43.33\% in the highest. Compactness came with a measurable cost when one label was used to summarize a unit. Although place and activity were unchanged within an episode, 9.55\% of episodes contained more than one reported mood. Using the first mood label throughout each episode recovered 90.87\% of the original mood observations. Retaining the links to member records keeps these changes available for analysis.

The classification experiments showed how the choice of features and evaluation protocol affected predictive utility. In the original Random Forest ablation under repeated row-wise cross-validation, adding precomputed episode and context memberships to the integrated attributes increased mood Macro-F1 from 0.4572 to 0.4856. The controlled validation assessed current-state classification on matched diary records, with contextual features reconstructed separately within each partition. Under chronological holdout with LightGBM, mood Macro-F1 was 0.5023 with integrated attributes alone, 0.5122 after adding summaries of the current episode, and 0.4945 with the MultiContext features. Across chronological and whole-component holdouts, contextual summaries showed no consistent Macro-F1 advantage. The contribution is an assessment of the organizational
properties of the representation and the task-dependent behavior
of its tested feature projections.

The case study covered 158 students at one university in Trento over
four weeks. The reported compression rates and classification scores
therefore describe the routines, diary categories, and data coverage
of this cohort. The EETG specifies how observations can be organized
into episodes and contexts. Applying it to another dataset requires
mapping that dataset's observations to place and activity and
evaluating the resulting units under its sampling schedule. Future
work will examine independent populations and geographical settings,
longer observation periods, and prediction for participants excluded
from model training. The membership links could support diary retrieval and annotation
review. For example, a reviewer could retrieve all activities
recorded at home or inspect an episode in which the reported mood
changed. We plan to assess retrieval accuracy and the time required
to trace a summary to its source records. Future work on graph
neural networks will need to control access to linked location and
social data and to test transfer across participants whose routines
and graph structures differ.

\section*{Code and data availability}
The implementation will be released upon acceptance through a
public GitHub repository. The repository URL and archival DOI will be added to the accepted manuscript before publication.
The release will include scripts for partition-specific episode
and context feature construction, chronological and whole-component
validation, model configuration and preprocessing, participant-level
statistical comparisons, minimum-support sensitivity analysis,
and compression and label-reconstruction analyses. It will also
include dependency specifications and instructions describing
the required input tables, their schemas, validation settings,
and data-access requirements. 

The validation starts from the supplied integrated diary and
participant ID.  The documented limitations of
those procedures are described in
Section~\ref{sec:SU2OSM2 Data Formalization}. The diary data originate from the SmartUnitn2 (SU2) project.
Dataset information and access conditions are available at
\url{https://datascientia.disi.unitn.it/projects/su2/}.
Spatial attributes were derived from OpenStreetMap.
Participant-level data are not redistributed with this manuscript,
and access remains subject to the source providers' conditions.

\backmatter

\bibliography{mybibliography}

\end{document}